\documentclass[10pt,twocolumn]{article}
\usepackage[margin=0.75in,columnsep=0.25in]{geometry}
\usepackage[utf8]{inputenc}
\usepackage[T1]{fontenc}
\usepackage{lmodern}
\usepackage{amsmath,amssymb}
\usepackage{booktabs}
\usepackage{graphicx}
\usepackage[numbers]{natbib}
\usepackage[hidelinks]{hyperref}

\title{What Predicts Forgetting in LoRA Fine-Tuning Across Optimizers}
\author{Zhiyong Jin\\ Meta\\ \texttt{zhiyongjin@meta.com}}
\date{}

\begin{document}
\maketitle
\begin{abstract}
Which property of a fine-tuning update determines how much a language model forgets?
Recent work argues that the KL divergence from the base model on the new task is the one consistent predictor.
We test candidate predictors under a stricter protocol: we change the optimizer while holding task, model and LoRA adapter fixed, fit forgetting as a monotone function of each candidate on all optimizers but one, and predict the held-out optimizer.
On Llama-3.2 1B and 3B fine-tuned on grade-school math, KL and weight distance fit pooled runs in-sample but predict held-out optimizers no better than a constant ($R^2\le0.11$): at equal KL, optimizers whose updates differ in shape from AdamW's forget 20--80\% more.
The predictor that transfers is the K-FAC form of the Fisher-weighted update size on general text, $\operatorname{tr}(\Delta W^\top G\,\Delta W\,\Sigma)$, which combines the second moment $\Sigma$ of each layer's inputs with the second moment $G$ of the loss gradient at its outputs: it predicts held-out optimizers with $R^2$ 0.55--0.79 in all four model, dataset and adapter settings, including LoRA on all linear layers.
Its gradient-free special case $G=I$, $\|\Delta W\|_\Sigma^2=\mathbb{E}_x\|\Delta W x\|^2$, does as well when only the attention projections are adapted ($R^2$ 0.67--0.77) but not when the MLP is adapted (0.22).
A causal test confirms the role of the input subspace: removing from every update the principal subspace of general-text inputs reduces forgetting ninefold at unchanged task accuracy and unchanged KL, whereas removing a random or least-energy subspace of the same dimension does not reduce forgetting.
Forgetting under LoRA fine-tuning is governed by where the update falls relative to the inputs and loss sensitivity of general text, not by how far the model moves in weight space or in its output distribution on the new task.

\end{abstract}

\section{Introduction}
\label{sec:intro}

Fine-tuning a pretrained language model on a narrow task degrades capabilities it was not trained for.
Parameter-efficient methods such as LoRA \citep{hu2022lora} reduce this forgetting but do not remove it \citep{biderman2024lora,kalajdzievski2024scaling}.
Every mitigation commits to an account of what causes it.
Penalties on parameter change and optimizers that keep the model close to its pretrained weights, such as EWC \citep{kirkpatrick2017ewc} and MoFO \citep{chen2025mofo}, assume that forgetting grows with how far the parameters move.
Approaches built on the output distribution assume that it grows with how far the model's predictions move; \citet{shenfeld2026rlrazor} compare candidate predictors across supervised and reinforcement-learning fine-tuning and conclude that the forward KL divergence from the base model, measured on the new task, is the one consistent predictor of forgetting.

These accounts are usually tested by correlating forgetting with a candidate quantity across runs of one optimizer that differ in learning rate, number of steps or data.
Such a test cannot separate them.
Within one optimizer, weight distance, KL and forgetting all grow as training proceeds, so each of them fits forgetting well, and a quantity that merely grows alongside forgetting is indistinguishable from one that causes it.
To separate the accounts, one has to change how the update is produced without changing what is learned.

We do this in two ways.
First, we use optimizers as probes.
AdamW, Cautious AdamW, AdEMAMix, MoFO and a subspace-restricted AdamW reach similar task loss with updates of different shape.
If a quantity explains forgetting, runs of all optimizers should fall on one curve when forgetting is plotted against it.
We test this out of sample: we fit forgetting as a monotone function of the quantity on all optimizers but one and predict the held-out optimizer (Section~\ref{sec:lomo}).
Second, we intervene on the update directly, changing only the input directions it may act on, and compare against controls that remove the same number of directions chosen at random or by least input energy (Section~\ref{sec:interventions}).

We fine-tune Llama-3.2 1B and 3B with LoRA on two grade-school math datasets and measure forgetting as the increase in language-modeling loss on WikiText and C4.
Weight distance and KL fit the pooled runs in-sample but fail the out-of-sample test in every setting, with $R^2$ at most 0.11: at equal KL, the subspace-restricted AdamW, MoFO and AdEMAMix forget 20--80\% more than AdamW.
What does transfer across optimizers is the K-FAC form of the Fisher-weighted update size on general text, $\operatorname{tr}(\Delta W^\top G\,\Delta W\,\Sigma)$, with $\Sigma$ the second moment of a layer's inputs and $G$ that of the loss gradient with respect to its outputs.
It predicts held-out optimizers with $R^2$ of 0.55--0.79 in every setting, and at least 0.37 when any one optimizer is removed from the pool.
Its gradient-free special case $G=I$, the size of the update on the inputs each layer actually receives, $\|\Delta W\|_\Sigma^2=\mathbb{E}_x\|\Delta Wx\|^2=\operatorname{tr}(\Delta W\Sigma\Delta W^\top)$, does as well when LoRA adapts the attention query and value projections ($R^2$ 0.67--0.77), but not when it adapts all linear layers (0.22), where AdEMAMix forgets far more than its input-weighted update size predicts.
The diagonal Fisher used by EWC is unreliable throughout.
The interventions show that the input side of this account is causal.
Removing from every LoRA update the principal subspace of general-text inputs reduces forgetting ninefold at unchanged task accuracy, although it leaves KL unchanged and increases $\|\Delta W\|_F$; removing a random or least-energy subspace of the same dimension does not reduce forgetting.
Initializing the adapter in the null space of general-text activations, as LoRA-Null \citep{tang2025loranull} does, is not enough: training moves the update back into the principal subspace, and forgetting falls by only 20\%.

Forgetting under LoRA fine-tuning is therefore determined by where the update lands relative to the inputs and loss sensitivity of general text rather than by how large it is or how much it changes the model's predictions on the new task.
This has two practical consequences.
KL on the new task, which is often used as a proxy or regularization target for retaining capabilities, can stay fixed while forgetting changes by an order of magnitude.
And a constraint on the input subspace has to hold throughout training; about a thousand tokens of general text suffice to estimate the subspace well enough to remove most of the forgetting.
Neither predictor is new: the input-weighted norm is what linear theories of forgetting predict \citep{doan2021ntk,evron2022catastrophic}, and the K-FAC form is the curvature approximation of online Laplace penalties \citep{ritter2018online}.
What we add is evidence that the K-FAC form explains forgetting in fine-tuned LLMs where the measures used in practice do not, and that its input factor alone suffices only when the attention projections are adapted.

Our contributions are:
\begin{itemize}
  \item A leave-one-optimizer-out test for predictors of forgetting, under which weight distance, the new-task KL divergence and the diagonal Fisher fail although they fit in-sample (Section~\ref{sec:predictors}).
  \item Evidence across optimizers, model sizes, adapter placements and two evaluation corpora that the K-FAC Fisher form predicts forgetting out of sample, and that its gradient-free input factor $\|\Delta W\|_\Sigma$ suffices for attention adapters but not when the MLP is adapted (Sections~\ref{sec:predictors} and~\ref{sec:statistics}).
  \item A causal test with dimension-matched controls showing that forgetting follows the principal input subspace of the update, and that KL and forgetting can be dissociated by an intervention that does not change the optimizer (Section~\ref{sec:causal}).
\end{itemize}

\section{Related Work}
\label{sec:related}

\paragraph{What predicts forgetting.}
\citet{biderman2024lora} show that LoRA forgets less than full fine-tuning but also learns less, with the two tracing a largely shared learning--forgetting curve, and \citet{kalajdzievski2024scaling} find that forgetting under LoRA follows a shifted power law in the number of fine-tuned parameters and update steps.
Closest to our question, \citet{shenfeld2026rlrazor} compare candidate predictors of forgetting across SFT and on-policy RL runs and conclude that the forward KL divergence $\mathbb{E}_{x\sim\tau}[\mathrm{KL}(\pi_0\,\|\,\pi)]$ on the new task is the only consistent predictor, ahead of weight-change, Fisher-weighted and activation-change measures.
Their evidence is an in-sample fit of forgetting against KL, with the optimizer held fixed (AdamW).
\citet{rofin2026learning} show that at equal SFT loss larger learning rates cause more forgetting, a gap they do not attribute to the size of the update; \citet{marek2026forgetting} relate forgetting to remaining model capacity and learning rate and remove it with self-generated replay.
\citet{shuttleworth2025illusion} locate forgetting in \emph{intruder dimensions} of LoRA-tuned weights, and \citet{jiang2025function} attribute forgetting in continual instruction tuning to shifts in function-vector activations rather than overwritten circuits.
\citet{harmon2025mapping} measure forgetting per sample as correct-to-incorrect transitions.
We ask the predictor question under a different and stricter test: we vary the \emph{optimizer} (and learning rate) while holding the task, model and adapter fixed, and score each candidate by how well a single monotone curve fitted on the other optimizers predicts the held-out one.
Under this test the forward KL and the weight distance $\|\Delta W\|_F$ fit pooled runs well in-sample but fail out of sample, because optimizers with different update geometry (AdEMAMix, MoFO, a subspace-restricted AdamW) forget substantially more at equal KL and equal $\|\Delta W\|_F$.

\paragraph{Linear theory.}
In linear regression and in the NTK regime, forgetting of an earlier task is governed by how the later update overlaps with the earlier task's feature covariance, i.e.\ by principal angles between task subspaces \citep{doan2021ntk,evron2022catastrophic}.
The activation-weighted update size we study, $\mathbb{E}_x\|\Delta W x\|^2=\operatorname{tr}(\Delta W\Sigma\Delta W^\top)$ with $\Sigma$ the second moment of a layer's inputs on general text, is the layer-wise analogue of this quantity for a LoRA update.
These results motivate the quantity but do not establish that it explains forgetting in a deep nonlinear LLM, or that it does so better than the KL and weight-distance measures used in practice; this is what we test empirically.

\paragraph{Fisher and second-order penalties.}
EWC \citep{kirkpatrick2017ewc} penalizes parameter changes weighted by a diagonal Fisher approximation, and \citet{ritter2018online} replace it with a Kronecker-factored (K-FAC) approximation $F\approx\Sigma\otimes G$ that keeps the interaction between the second moment $\Sigma$ of a layer's inputs and the second moment $G$ of the gradient at its outputs.
The activation-weighted update size is the K-FAC quadratic form with $G$ replaced by the identity, so it needs no gradients.
We include both Fisher variants as predictors, and find that the full K-FAC form is needed when the MLP layers are adapted.

\paragraph{Constraining updates to the null space of input activations.}
A large family of methods keeps a model's outputs on protected inputs unchanged by restricting updates to the orthogonal complement of those inputs' activation subspace.
In continual learning, GPM \citep{saha2021gpm} and Adam-NSCL \citep{wang2021nscl} project gradients away from the input subspaces of earlier tasks, and InfLoRA \citep{liang2024inflora} and SPACE-LoRA \citep{yoo2026spacelora} apply the same idea to LoRA, whereas O-LoRA \citep{wang2023olora} keeps each task's LoRA subspace orthogonal to those of earlier tasks.
SPACE-LoRA projects the down-projection after every step, $A\leftarrow A(I-VV^\top)$, with $V$ the leading eigenvectors of the Gram matrix of past activations.
In knowledge editing, AlphaEdit \citep{fang2025alphaedit} projects edits onto the null space of preserved keys.
For fine-tuning without forgetting, LoRA-Null \citep{tang2025loranull}, KORE \citep{jiang2026kore} and NB-LoRA \citep{fang2026nblora} initialize or reparameterize LoRA in the approximate null space of activations of knowledge to be preserved, and CorDA \citep{yang2024corda} uses activation covariances to choose which weight components to adapt.
Our input-subspace projection is a member of this family and is not proposed as a new method.
We use it as a causal test of the predictor: removing the principal input subspace of general text from the update, and comparing against random and least-energy subspaces of the same dimension, tells us whether forgetting depends on where the update lands rather than on how much capacity the adapter retains.
We compare against LoRA-Null as the closest fine-tuning baseline.

\paragraph{Constraining updates relative to the weight spectrum.}
Another line constrains updates relative to the singular structure of the pretrained weight rather than the input distribution.
MiLoRA \citep{wang2025milora} adapts only the minor singular components, \citet{quercia2026least} find that intermediate components give a better performance--forgetting trade-off, CLoRA \citep{lu2025clora} regularizes the update against a fixed subspace, and OPLoRA \citep{xiong2026oplora} makes the update orthogonal to the top-$k$ left and right singular subspaces of $W_0$, reporting that lower overlap with these subspaces goes with better retention.
Safe LoRA \citep{hsu2024safelora} also projects the LoRA update, but onto a subspace defined in weight space by the difference between an aligned model and its unaligned base, after training and without data, to preserve safety alignment rather than general capability; its subspace comes from weights, ours from the activations of general text.
In our runs, OPLoRA reduces forgetting far less than the input-subspace projection at matched task performance (Section~\ref{sec:causal}).

\paragraph{Optimizers that mitigate forgetting.}
MoFO \citep{chen2025mofo} reduces forgetting in full fine-tuning by updating only the largest-momentum entries of each parameter block, keeping the model close to its pretrained weights.
We use MoFO, Cautious \citep{liang2024cautious}, AdEMAMix \citep{pagliardini2024ademamix} and a subspace-restricted AdamW as optimizers with different update geometry, not as methods to compare.
At equal $\|\Delta W\|_F$ MoFO forgets more than AdamW in our LoRA setting, so staying close to the pretrained weights is not by itself what limits forgetting.

\section{Method}
\label{sec:method}

\paragraph{Setting.}
A LoRA adapter replaces the output $W_0x$ of a frozen linear layer by $(W_0+\Delta W)x$ with $\Delta W=sBA$, $B\in\mathbb{R}^{d_\text{out}\times r}$, $A\in\mathbb{R}^{r\times d_\text{in}}$ and scale $s$.
We fine-tune on a new task and measure forgetting as the increase in language-modeling (LM) loss on held-out general text.
For each adapted layer $l$ we write $x$ for its input when the base model processes general text and $\Sigma_l=\mathbb{E}[xx^\top]$ for the second moment of these inputs.

\subsection{Candidate predictors}
\label{sec:predictors-def}

\paragraph{Weight distance.}
$\|\Delta W\|_F=\big(\sum_l\|\Delta W_l\|_F^2\big)^{1/2}$, the quantity that weight-space penalties and methods that stay close to the pretrained weights control.

\paragraph{Output KL on the new task.}
$\mathrm{KL}(\pi_0\,\|\,\pi)$, the forward KL from the base model's next-token distribution $\pi_0$ to the fine-tuned model's $\pi$, averaged over the answer tokens of new-task examples under teacher forcing.
This is the direction and distribution used by \citet{shenfeld2026rlrazor}.

\paragraph{Activation-weighted update norm.}
On a general-text input $x$, the update changes the layer's output by $\Delta Wx$.
Its mean squared size is
\begin{equation}
\begin{split}
\|\Delta W\|_\Sigma^2&=\mathbb{E}_x\|\Delta Wx\|^2\\
&=\operatorname{tr}(\Delta W\,\Sigma\,\Delta W^\top)=\|\Delta W\,\Sigma^{1/2}\|_F^2 .
\end{split}
\label{eq:awn}
\end{equation}
It differs from $\|\Delta W\|_F^2$ only in weighting each input direction by its energy on general text: an update along directions that the layer rarely receives on general text has small $\|\Delta W\|_\Sigma$ however large its Frobenius norm.
Because output scales differ across layers, we normalize by the size of the base layer's output and average over the $L$ adapted layers, reporting $\frac{1}{L}\sum_l\|\Delta W_l\|_{\Sigma_l}/\|W_{0,l}\|_{\Sigma_l}$; for brevity we refer to this normalized quantity as $\|\Delta W\|_\Sigma$ in the experiments.
For a rank-$r$ update, $\|\Delta W\|_\Sigma^2=s^2\operatorname{tr}\big((B^\top B)(A\Sigma A^\top)\big)$, which costs $O(r\,d_\text{in}^2+r^2d_\text{out})$ per layer once $\Sigma_l$ is known and does not depend on the number of tokens.

\paragraph{Fisher forms.}
If the base model is near a stationary point of the general-text loss $\mathcal{L}_0$, a parameter change $\delta$ increases it by approximately $\tfrac12\delta^\top F\delta$, where the Fisher information $F$ stands in for the Hessian.
The K-FAC approximation \citep{ritter2018online} factorizes the Fisher of a layer as $F_l\approx\Sigma_l\otimes G_l$, where $G_l=\mathbb{E}[gg^\top]$ is the second moment of the per-token gradient $g$ of $\mathcal{L}_0$ with respect to the layer's output, giving
\begin{equation}
\delta^\top F_l\,\delta\approx\operatorname{tr}(\Delta W_l^\top G_l\,\Delta W_l\,\Sigma_l).
\label{eq:kfac}
\end{equation}
Equation~\eqref{eq:awn} is this form with $G_l=I$: it keeps the input weighting and counts all output directions equally, so it needs no gradients.
The diagonal Fisher used by EWC \citep{kirkpatrick2017ewc}, $\sum_{ij}F_{l,ij}\,\Delta W_{l,ij}^2$ with $F_{l,ij}=\mathbb{E}[g_i^2x_j^2]$, keeps per-coordinate input energy but discards correlations between input coordinates, so it cannot tell whether an update is aligned with the principal input subspace or orthogonal to it.
We report both Fisher forms summed over layers.

All statistics ($\Sigma_l$, $G_l$, $F_l$) are estimated once, on the base model, from a small sample of general text that is disjoint from the text used to measure forgetting.

\subsection{Leave-one-optimizer-out test}
\label{sec:lomo}

Within the runs of one optimizer, every candidate above grows with training, as does forgetting, so every candidate fits forgetting well.
A candidate that explains forgetting should do more: runs produced by optimizers with different update geometry should fall on the same curve.
We record each run at regular intervals, giving points $(u_i,f_i,o_i)$ of predictor value, forgetting and optimizer.
For each optimizer $o$, we fit forgetting as a non-decreasing function $\hat f_{-o}$ of the predictor by isotonic regression on the points of all other optimizers, and predict the points of $o$ whose predictor value lies inside the fitted range, without extrapolation.
The leave-one-optimizer-out (LOMO) $R^2$ is
\begin{equation}
R^2_\text{LOMO}=1-\frac{\sum_i\big(f_i-\hat f_{-o_i}(u_i)\big)^2}{\sum_i(f_i-\bar f)^2},
\end{equation}
where both sums run over all predicted points and $\bar f$ is their mean.
Isotonic regression assumes only that more of the predictor means more forgetting, not a functional form.
We also report the in-sample $R^2$ of a single isotonic fit to all points.
A predictor that fits well in-sample but has low LOMO $R^2$ tracks forgetting within each optimizer but places different optimizers on different curves.
Since one optimizer that forgets unusually much can dominate either number, we repeat the test with each optimizer removed from the pool.
The same protocol applies with interventions in place of optimizers as groups (Section~\ref{sec:causal}).

\subsection{Interventions}
\label{sec:interventions}

\paragraph{Input-subspace projection.}
Let $\Sigma_l=U\Lambda U^\top$ with eigenvalues in decreasing order, and let $P\in\mathbb{R}^{d_\text{in}\times k}$ contain the first $k$ eigenvectors, with $k$ the smallest number whose eigenvalues cover a fraction $e$ of $\operatorname{tr}\Sigma_l$.
Before training and after every optimizer step we set $A\leftarrow A-APP^\top$.
Then $\Delta WP=0$: the update cannot act on the input components in $\operatorname{span}(P)$, which carry a fraction $e$ of the general-text input energy, and is otherwise unconstrained.
This projection belongs to a family of existing null-space methods (Section~\ref{sec:related}); we use it as a test of the predictor, not as a proposed method.

\paragraph{Controls.}
To separate where the update may go from how many directions it may use, we remove a subspace of the same dimension $k$ chosen either at random (an orthonormalized Gaussian matrix) or as the $k$ eigenvectors of $\Sigma_l$ with the least energy.
All three variants leave the adapter the same number of trainable input directions.

\paragraph{Penalty and baselines.}
As a soft version of the projection we add $\lambda\sum_l\|\Delta W_l\|_{\Sigma_l}^2/\|W_{0,l}\|_{\Sigma_l}^2$ to the training loss.
We compare against three baselines: LoRA-Null \citep{tang2025loranull}, which initializes the adapter in the approximate null space of the activations to be preserved and then trains it without constraint; OPLoRA \citep{xiong2026oplora}, which keeps the update orthogonal to the top-$k$ left and right singular subspaces of $W_0$; and an $L_2$ penalty $\lambda\sum_l\|\Delta W_l\|_F^2$.

\begin{figure*}[t]
\centering
\includegraphics[width=\textwidth]{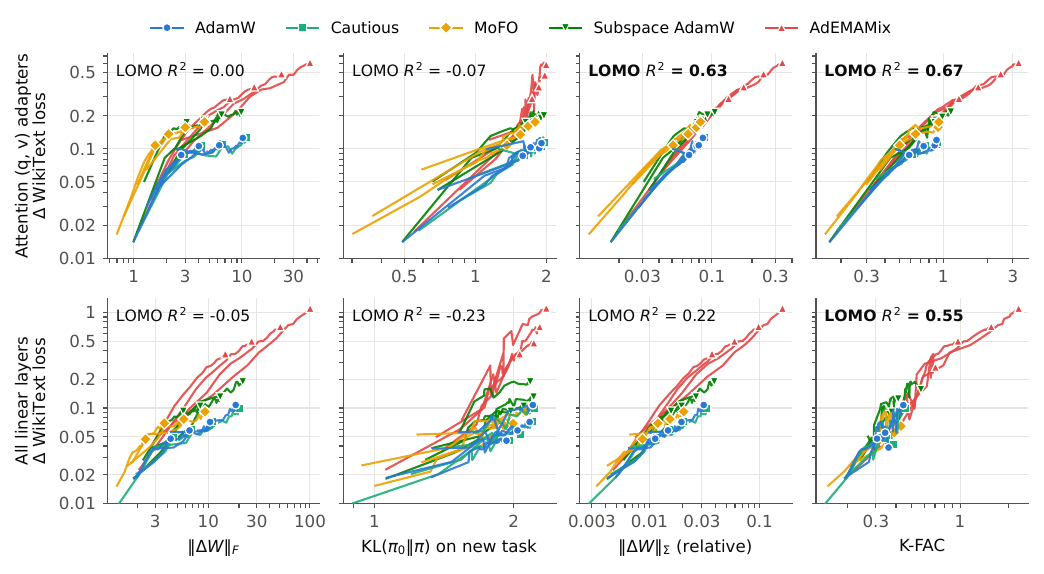}
\caption{Forgetting (increase in WikiText loss) against four candidate predictors along training, 1B MetaMath, log--log axes. Each line is one run (one optimizer at one learning rate, seed 0, evaluated every 50 steps); markers show the end of training. Top: LoRA on the attention query and value projections; bottom: LoRA on all linear layers. If a predictor explains forgetting, all optimizers fall on one curve. Under $\|\Delta W\|_F$ and KL they do not; under $\|\Delta W\|_\Sigma$ they do for attention adapters but not when all layers are adapted, where AdEMAMix lies above the others; under K-FAC they do in both. Panel labels give the LOMO $R^2$ of these seed-0 runs; Table~\ref{tab:lomo} averages over seeds. Points with forgetting below 0.01 are not shown.}
\label{fig:predictors}
\end{figure*}

\begin{table*}[t]
\centering
\footnotesize
\caption{Leave-one-optimizer-out $R^2$ of WikiText forgetting. The two 1B attention-adapter rows give mean $\pm$ standard deviation over three seeds, with LOMO computed separately for each seed; the 3B and all-linear rows use a single seed. Second line of each setting: range over the pools obtained by removing one optimizer (five per seed, all seeds). In-sample $R^2$ of a single monotone fit is at least 0.56 for every predictor, setting and seed.}
\label{tab:lomo}
\setlength{\tabcolsep}{5pt}
\begin{tabular}{lccccc}
\toprule
Setting & $\|\Delta W\|_F$ & KL & $\|\Delta W\|_\Sigma$ & K-FAC & diag.\ Fisher \\
\midrule
\multicolumn{6}{l}{\emph{Attention (q, v) adapters}} \\
1B, GSM8K & 0.06$\pm$.06 & 0.03$\pm$.03 & 0.69$\pm$.08 & 0.79$\pm$.02 & 0.22$\pm$.10 \\
 & {\scriptsize($-$0.33, 0.25)} & {\scriptsize($-$0.31, 0.39)} & {\scriptsize(0.49, 0.78)} & {\scriptsize(0.65, 0.83)} & {\scriptsize(0.05, 0.82)} \\[3pt]
1B, MetaMath & $-$0.03$\pm$.02 & $-$0.08$\pm$.07 & 0.67$\pm$.04 & 0.62$\pm$.09 & 0.22$\pm$.04 \\
 & {\scriptsize($-$0.45, 0.17)} & {\scriptsize($-$0.46, 0.18)} & {\scriptsize(0.41, 0.68)} & {\scriptsize(0.37, 0.66)} & {\scriptsize(0.08, 0.65)} \\[3pt]
3B, MetaMath & $-$0.06 & $-$0.13 & 0.77 & 0.75 & 0.02 \\
 & {\scriptsize($-$0.46, 0.27)} & {\scriptsize($-$0.53, 0.12)} & {\scriptsize(0.56, 0.78)} & {\scriptsize(0.54, 0.72)} & {\scriptsize($-$0.10, 0.85)} \\
\midrule
\multicolumn{6}{l}{\emph{All linear layers}} \\
1B, MetaMath & $-$0.05 & $-$0.23 & 0.22 & \textbf{0.55} & 0.04 \\
 & {\scriptsize($-$0.48, 0.22)} & {\scriptsize($-$0.44, 0.21)} & {\scriptsize($-$0.16, 0.49)} & {\scriptsize(0.45, 0.76)} & {\scriptsize($-$0.23, 0.61)} \\
\bottomrule
\end{tabular}
\end{table*}

\section{Experimental Setup}
\label{sec:setup}

\paragraph{Models, tasks and adapters.}
We fine-tune Llama-3.2-1B and Llama-3.2-3B \citep{grattafiori2024llama3} on grade-school math in two variants: the GSM8K training set \citep{cobbe2021gsm8k} for two epochs (7{,}473 examples, 936 steps), and 15{,}000 GSM8K-derived examples of MetaMathQA \citep{yu2024metamath} for one epoch (938 steps).
The loss is computed on answer tokens only, with the prompt \texttt{Question: \{q\}\textbackslash nAnswer:}.
We apply LoRA \citep{hu2022lora} to the query and value projections of every layer, with rank $r=8$, $\alpha=16$ and no dropout, and train with batch size 16, maximum length 512, 6\% linear warmup followed by linear decay, gradient clipping at 1.0 and no weight decay.
Task accuracy is exact match of the final number under greedy decoding (at most 256 new tokens) on 500 GSM8K test problems.
To test whether the results depend on which layers are adapted, we repeat the 1B MetaMath setting with LoRA on all linear layers (query, key, value and output projections and the three MLP projections).

\paragraph{Optimizers.}
To vary the geometry of the update while holding task, model and adapter fixed, we train with five optimizers, each at learning rates $\{5\times10^{-5},10^{-4},2\times10^{-4},4\times10^{-4}\}$:
AdamW \citep{loshchilov2019adamw};
Cautious AdamW \citep{liang2024cautious}, which zeroes update coordinates whose sign disagrees with the current gradient;
AdEMAMix \citep{pagliardini2024ademamix} with a slow momentum ($\beta_3=0.999$, $\alpha=5$);
MoFO \citep{chen2025mofo}, which updates only the 10\% of entries of each tensor with the largest momentum;
and a subspace-restricted AdamW that every 50 steps computes the top-4 singular subspace of a slow momentum ($\beta=0.99$) and scales the update component outside it by 0.1, renormalizing to the original update norm.
Here MoFO and the subspace-restricted AdamW serve not as forgetting mitigations but as optimizers whose updates have a different shape from AdamW's at similar task loss.

\paragraph{Measuring forgetting.}
Our main measure is the increase in language-modeling loss of the fine-tuned model over the base model on 64 chunks of 256 tokens from each of two corpora: the WikiText-2 test set \citep{merity2017pointer} and the C4 validation set \citep{raffel2020t5}.
We evaluate it every 50 steps, so each run gives a trajectory of about 20 points rather than a single endpoint.
As a downstream measure we score 500 ARC-Easy test questions (sampled per seed) \citep{clark2018arc} by log-likelihood of each answer option and report the change in the negative log-probability of the correct option, both with the training prompt template and with the bare question.
For the interventions we also score, without any template, fixed samples of 1{,}000 questions from ARC-Challenge \citep{clark2018arc} and MMLU \citep{hendrycks2021mmlu}.

\paragraph{Predictors and test.}
We compute the predictors of Section~\ref{sec:predictors-def} at every evaluation point.
KL is averaged over the answer tokens of 32 training examples.
$\Sigma_l$, $G_l$ and $F_l$ are estimated from 16 chunks of 256 tokens taken after the chunks used to measure forgetting; unless stated otherwise they come from WikiText, and we also compute them on C4.
The LOMO test (Section~\ref{sec:lomo}) pools the trajectory points of all learning rates of an optimizer and holds out one optimizer at a time; we report it for WikiText forgetting and, where noted, for C4.

\begin{table*}[t]
\centering
\footnotesize
\caption{Interventions on 1B MetaMath at learning rate $2\times10^{-4}$, mean over three seeds ($\pm$ standard deviation for accuracy and forgetting; the standard deviations of $\|\Delta W\|_F$, KL and $\|\Delta W\|_\Sigma$ are below 2\%, 6\% and 2\% of the mean). The removed input subspace is projected out of the LoRA down-projection after every step; $k$ is the mean number of removed directions per module and ``energy'' the mean fraction of the input second moment they carry. Forgetting is the increase in LM loss.}
\label{tab:causal}
\setlength{\tabcolsep}{3pt}
\begin{tabular}{lrrcccccc}
\toprule
& & & GSM8K & & & & \multicolumn{2}{c}{Forgetting} \\
\cmidrule(lr){8-9}
Method & $k$ & energy & acc. & $\|\Delta W\|_F$ & KL & $\|\Delta W\|_\Sigma$ & WikiText & C4 \\
\midrule
none (AdamW)                 &   0 & --   & 18.5{\scriptsize$\pm$1.0} & 6.07 & 1.93 & 0.079 & 0.112{\scriptsize$\pm$.004} & 0.111{\scriptsize$\pm$.003} \\
\midrule
principal (90\%)             & 427 & 0.90 & 18.0{\scriptsize$\pm$0.2} & 6.92 & 1.88 & 0.013 & \textbf{0.012}{\scriptsize$\pm$.001} & \textbf{0.024}{\scriptsize$\pm$.002} \\
random, same $k$             & 427 & 0.21 & 18.5{\scriptsize$\pm$0.6} & 6.01 & 1.90 & 0.080 & 0.117{\scriptsize$\pm$.006} & 0.114{\scriptsize$\pm$.004} \\
least-energy, same $k$       & 427 & 0.00 & 18.0{\scriptsize$\pm$0.2} & 5.82 & 1.90 & 0.087 & 0.138{\scriptsize$\pm$.007} & 0.133{\scriptsize$\pm$.004} \\
principal (95\%)             & 692 & 0.95 & 16.4{\scriptsize$\pm$2.1} & 7.08 & 1.85 & 0.010 & \textbf{0.004}{\scriptsize$\pm$.000} & \textbf{0.010}{\scriptsize$\pm$.002} \\
random, same $k$             & 692 & 0.34 & 17.4{\scriptsize$\pm$0.9} & 5.99 & 1.88 & 0.078 & 0.113{\scriptsize$\pm$.009} & 0.109{\scriptsize$\pm$.005} \\
\midrule
$\|\Delta W\|_\Sigma$ penalty, $\lambda=10$ & --  & --   & 18.3{\scriptsize$\pm$1.1} & 4.82 & 1.82 & 0.005 & 0.017{\scriptsize$\pm$.002} & 0.025{\scriptsize$\pm$.001} \\
LoRA-Null \citep{tang2025loranull} & --  & --   & 18.0{\scriptsize$\pm$0.9} & 9.99 & 1.86 & 0.078 & 0.089{\scriptsize$\pm$.005} & 0.091{\scriptsize$\pm$.003} \\
OPLoRA, $k=64$ \citep{xiong2026oplora} & --  & --   & 18.1{\scriptsize$\pm$1.2} & 6.38 & 1.96 & 0.075 & 0.084{\scriptsize$\pm$.003} & 0.095{\scriptsize$\pm$.003} \\
$L_2$ penalty, $\lambda=10^{-2}$ & --  & --   & 15.9{\scriptsize$\pm$0.6} & 1.23 & 1.77 & 0.067 & 0.104{\scriptsize$\pm$.003} & 0.114{\scriptsize$\pm$.005} \\
\bottomrule
\end{tabular}
\end{table*}

\begin{figure*}[t]
\centering
\includegraphics[width=\textwidth]{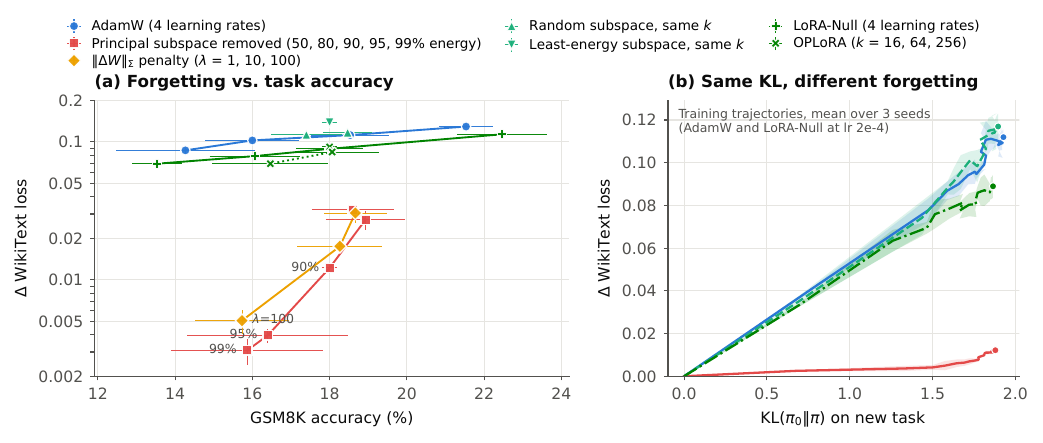}
\caption{Interventions on 1B MetaMath (attention adapters), mean $\pm$ standard deviation over three seeds. (a) Forgetting against GSM8K accuracy at the end of training; interventions use AdamW at learning rate $2\times10^{-4}$, and AdamW and LoRA-Null are shown at four learning rates. Removing the principal input subspace or penalizing $\|\Delta W\|_\Sigma$ moves runs an order of magnitude below AdamW at similar accuracy; dimension-matched random and least-energy subspaces, LoRA-Null and OPLoRA stay with AdamW. (b) Forgetting against the new-task KL along training: the principal-subspace projection reaches the same KL as AdamW with a ninth of the forgetting.}
\label{fig:causal}
\end{figure*}

\section{Results}
\label{sec:results}

\subsection{Weight distance and KL do not transfer across optimizers}
\label{sec:predictors}

Table~\ref{tab:lomo} and Figure~\ref{fig:predictors} give the main result.
Every predictor fits the pooled runs well in-sample: on 1B MetaMath the single-curve $R^2$ (mean over seeds) is 0.87 for $\|\Delta W\|_F$, 0.59 for KL, 0.97 for $\|\Delta W\|_\Sigma$, 0.97 for K-FAC and 0.90 for the diagonal Fisher.
Out of sample the picture separates.
$\|\Delta W\|_F$ and KL have LOMO $R^2$ of at most 0.11 in every setting and seed, and in no pool obtained by removing one optimizer does either exceed 0.39.
K-FAC is the only predictor that transfers in every setting: its LOMO $R^2$ is 0.55--0.79, and at least 0.37 in every reduced pool of every seed (the minimum occurs on one seed of 1B MetaMath; in every other setting the minimum is 0.45 or higher).
With attention adapters, $\|\Delta W\|_\Sigma$ does as well (0.67--0.77, at least 0.41 in every reduced pool): it is ahead of K-FAC on 1B MetaMath (0.67 vs.\ 0.62) and behind on 1B GSM8K (0.69 vs.\ 0.79), in both cases by about one standard deviation across seeds, so with attention adapters the output-gradient second moment $G$ adds little over the input statistics.
With LoRA on all linear layers the two separate: $\|\Delta W\|_\Sigma$ drops to 0.22 and becomes negative when the subspace-restricted AdamW is removed from the pool, while K-FAC keeps 0.55.
The difference comes from AdEMAMix.
Fitted on the other optimizers, the curve underpredicts AdEMAMix's forgetting by 0.098 on average under $\|\Delta W\|_\Sigma$ (0.249 under KL) but overpredicts it by 0.024 under K-FAC; with attention adapters the corresponding bias is at most 0.032 under $\|\Delta W\|_\Sigma$ and 0.034 under K-FAC (seed means where three seeds are available).
This is consistent with AdEMAMix's updates falling, when the MLP is adapted, more heavily on output directions to which the general-text loss is sensitive, which only $G$ accounts for.
The diagonal Fisher is in between: it fails when AdEMAMix is in the pool and recovers to 0.57--0.85 without it, so its failure across optimizers is specific to AdEMAMix; its failure on the interventions of Section~\ref{sec:causal} is not.

The failure of KL and weight distance is not driven by one outlier.
At matched KL on 1B MetaMath ($\mathrm{KL}=1.49$, interpolated within each run's trajectory and averaged over learning rates and seeds), AdamW and Cautious increase WikiText loss by 0.083 and 0.079, while the subspace-restricted AdamW, AdEMAMix and MoFO increase it by 0.132, 0.132 and 0.130.
At matched $\|\Delta W\|_F=2.26$, MoFO forgets 0.132 against AdamW's 0.070, although MoFO is designed to stay close to the pretrained weights.
The same ordering holds in the other settings, with a gap that varies by optimizer and setting: at $\mathrm{KL}=1.3$ on 1B GSM8K (three seeds) MoFO, AdEMAMix and the subspace-restricted AdamW increase WikiText loss by 0.148, 0.165 and 0.170 against AdamW's 0.113 (31--50\% more), and at $\mathrm{KL}=1.29$ at 3B by 0.054, 0.075 and 0.079 against 0.044 (20--78\% more).
At 3B, AdEMAMix at learning rate $2\times10^{-4}$ raises WikiText loss by 0.72 against AdamW's 0.08 at slightly higher task accuracy (49.4\% vs.\ 48.0\%).
$\|\Delta W\|_\Sigma$ does not remove all of these gaps: at matched $\|\Delta W\|_\Sigma$ the subspace-restricted AdamW and MoFO still forget somewhat more than AdamW (0.135 each vs.\ 0.088 at $\|\Delta W\|_\Sigma=0.063$ on 1B MetaMath), which is what limits its LOMO $R^2$ to 0.6--0.8.

\begin{figure*}[t]
\centering
\includegraphics[width=\textwidth]{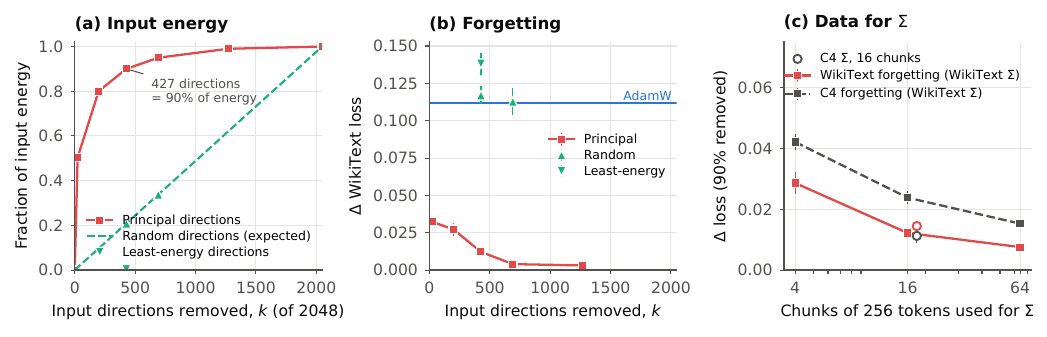}
\caption{The principal input subspace, 1B MetaMath (attention adapters, query and value inputs of dimension 2{,}048, averaged over modules), mean over three seeds. (a) Fraction of the general-text input second moment carried by the removed directions: principal directions at 50--99\% energy, dimension-matched random and least-energy directions, and the isotropic expectation $k/2048$. (b) WikiText forgetting after training with these directions removed from the LoRA update; the line marks AdamW. (c) Forgetting after removing the 90\%-energy principal subspace estimated from 4, 16 or 64 chunks of WikiText (filled) or from 16 chunks of C4 (open).}
\label{fig:energy}
\end{figure*}

\begin{figure*}[t]
\centering
\includegraphics[width=\textwidth]{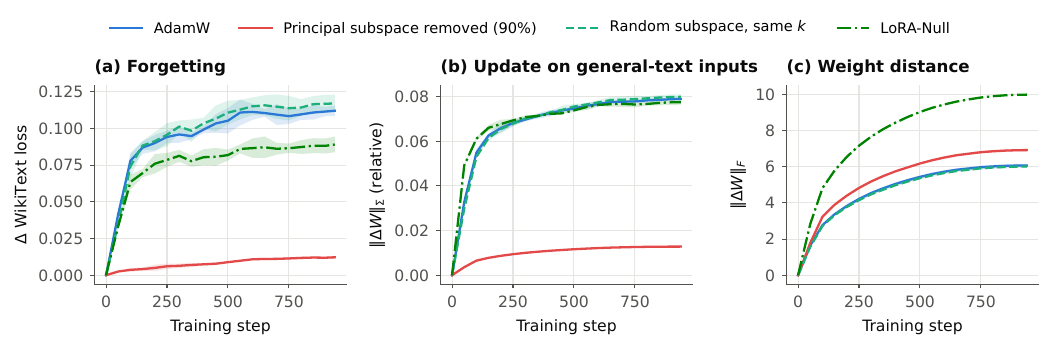}
\caption{Training dynamics on 1B MetaMath (attention adapters, learning rate $2\times10^{-4}$), mean over three seeds with $\pm$ one standard deviation shaded. (a) Forgetting, (b) $\|\Delta W\|_\Sigma$ relative to $\|W_0\|_\Sigma$, (c) $\|\Delta W\|_F$. LoRA-Null starts in the null space of general-text activations but its update on those inputs grows at least as fast as AdamW's; the principal-subspace projection keeps it small throughout while moving the weights further than AdamW.}
\label{fig:dynamics}
\end{figure*}

\subsection{Causal test: forgetting follows where the update lands}
\label{sec:causal}

The optimizer sweep is correlational.
To test whether the input subspace weighted by $\|\Delta W\|_\Sigma$ is causally responsible for forgetting, we train with AdamW at learning rate $2\times10^{-4}$ and change only where the update can land, using the projection, controls and baselines of Section~\ref{sec:interventions}, with $\Sigma_l$ from WikiText and $e\in\{0.9,0.95\}$.

Table~\ref{tab:causal} and Figure~\ref{fig:causal} show that only the principal subspace matters.
Removing it reduces WikiText forgetting from 0.112 to 0.012 (90\%) and 0.004 (95\%), with a similar reduction on C4 even though $P$ is computed on WikiText.
At 90\%, GSM8K accuracy is unchanged within seed variation (18.0 vs.\ 18.5); at 95\% and above it may cost about two points (16.4$\pm$2.1).
The random and least-energy subspaces of the same dimension leave forgetting unchanged or slightly increase it.
The contrast is large because general-text inputs are strongly anisotropic (Figure~\ref{fig:energy}a): 427 of 2{,}048 input directions carry 90\% of the energy, while a random subspace of that dimension carries 21\% and the least-energy one almost none.
The reduction therefore comes from where the update is allowed to go, not from a loss of adapter capacity.

The same runs give a test of the predictors that involves no change of optimizer.
The principal-subspace projection leaves KL essentially unchanged (1.88 vs.\ 1.93) and increases $\|\Delta W\|_F$ (6.92 vs.\ 6.07), while forgetting falls by a factor of nine; $\|\Delta W\|_\Sigma$ falls by a factor of six.
This holds throughout training, not only at the end: at every KL the projection forgets far less than AdamW (Figure~\ref{fig:causal}b), and its $\|\Delta W\|_F$ is above AdamW's at every step (Figure~\ref{fig:dynamics}c).
Treating each intervention as its own group, the LOMO $R^2$ over the AdamW, LoRA-Null and intervention runs (three seeds, no change of optimizer) is 0.90 for $\|\Delta W\|_\Sigma$, 0.87 for K-FAC, 0.05 for KL, $-0.08$ for $\|\Delta W\|_F$ and $-0.01$ for the diagonal Fisher; even in-sample, a single monotone curve in KL explains only 18\% of the variance, against 94\% for $\|\Delta W\|_\Sigma$.

Penalizing $\|\Delta W\|_\Sigma$ instead of projecting gives the same effect ($\lambda=10$: 0.017 at 18.3\% accuracy).
LoRA-Null, which initializes the adapter in the approximate null space of preserved activations but does not constrain later updates, reduces forgetting by only 20\% at learning rate $2\times10^{-4}$, and its $\|\Delta W\|_\Sigma$ stays at AdamW's level (0.078 vs.\ 0.079): training moves the update back into the principal input subspace.
Figure~\ref{fig:dynamics} shows that this happens early: at the first evaluation (step 50) LoRA-Null's $\|\Delta W\|_\Sigma$ is already above AdamW's (0.049 vs.\ 0.033), and from step 150 on it stays at AdamW's level, although its $\|\Delta W\|_F$ ends 65\% higher.

OPLoRA, which constrains the update relative to the singular subspaces of $W_0$ rather than the input distribution, reduces forgetting by 18--38\% depending on $k$ (WikiText forgetting 0.092, 0.084 and 0.069 for $k=16$, 64 and 256, three seeds; at $k=256$ GSM8K accuracy falls to 16.5$\pm$1.2), and an $L_2$ penalty on $\Delta W$ has almost no effect (0.104) although it shrinks $\|\Delta W\|_F$ fivefold.

The projection works the same way when all linear layers are adapted (one seed).
Removing the principal subspace (90\% energy, 513 directions per module on average) reduces WikiText forgetting from 0.071 to 0.004 and C4 forgetting from 0.063 to 0.012, and K-FAC from 0.32 to 0.07, while KL stays at 2.13 against 2.16; the random subspace of the same dimension leaves forgetting unchanged (0.070 and 0.060).
Here the projection costs four points of GSM8K accuracy (28.0\% against 32.0\%, random subspace 30.8\%), about two standard errors of a single evaluation on 500 problems.
LoRA-Null halves WikiText forgetting in this setting (0.034) but not C4 forgetting (0.056).

\begin{table}[t]
\centering
\small
\caption{Downstream forgetting without a prompt template, 1B MetaMath at learning rate $2\times10^{-4}$, mean $\pm$ standard deviation over three seeds (a separate set of runs with the configuration and seeds of Table~\ref{tab:causal}; LM-loss forgetting agrees with Table~\ref{tab:causal} within 0.002). $\Delta$NLL is the increase in the negative log-probability of the correct option; base accuracies are 30.0 (ARC-Challenge), 32.0 (MMLU) and 60.2 (bare ARC-Easy).}
\label{tab:downstream}
\footnotesize
\setlength{\tabcolsep}{2.5pt}
\begin{tabular}{lccc}
\toprule
Method & ARC-C & MMLU & ARC-E \\
\midrule
AdamW                            & 0.507{\scriptsize$\pm$.032} & 0.565{\scriptsize$\pm$.032} & 0.263{\scriptsize$\pm$.054} \\
\midrule
principal subspace (90\%)        & \textbf{0.342}{\scriptsize$\pm$.005} & \textbf{0.253}{\scriptsize$\pm$.021} & \textbf{0.149}{\scriptsize$\pm$.029} \\
random subspace, same $k$        & 0.512{\scriptsize$\pm$.045} & 0.521{\scriptsize$\pm$.032} & 0.254{\scriptsize$\pm$.059} \\
principal subspace (95\%)        & \textbf{0.286}{\scriptsize$\pm$.006} & \textbf{0.189}{\scriptsize$\pm$.021} & \textbf{0.135}{\scriptsize$\pm$.018} \\
\midrule
$\|\Delta W\|_\Sigma$ penalty, $\lambda=10$ & 0.296{\scriptsize$\pm$.013} & 0.295{\scriptsize$\pm$.006} & 0.146{\scriptsize$\pm$.023} \\
LoRA-Null init                   & 0.584{\scriptsize$\pm$.003} & 0.491{\scriptsize$\pm$.025} & 0.263{\scriptsize$\pm$.025} \\
OPLoRA, $k=64$                   & 0.441{\scriptsize$\pm$.024} & 0.478{\scriptsize$\pm$.018} & 0.226{\scriptsize$\pm$.037} \\
\bottomrule
\end{tabular}
\end{table}

\begin{figure*}[t]
\centering
\includegraphics[width=\textwidth]{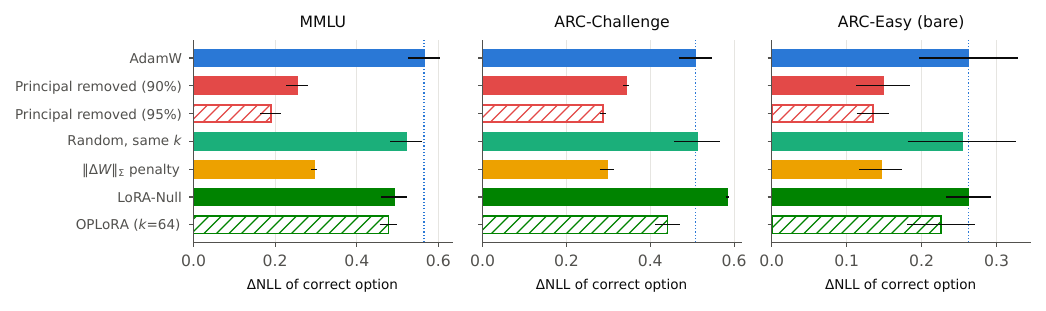}
\caption{Downstream forgetting without a prompt template: increase in the negative log-probability of the correct option, 1B MetaMath at learning rate $2\times10^{-4}$, mean $\pm$ standard deviation over three seeds (same runs as Table~\ref{tab:downstream}). The dotted line marks AdamW. Hatched bars distinguish methods that share a color: the 95\% projection (red) and OPLoRA (green).}
\label{fig:downstream}
\end{figure*}

\subsection{Downstream forgetting and prompt format}
\label{sec:arc}

With the training template, ARC-Easy accuracy of the 1B model falls by 3--8 points after AdamW fine-tuning (66--67\% before; 5.5$\pm$1.2 at learning rate $2\times10^{-4}$, three seeds), and no intervention prevents this: the principal-subspace projection, which removes nearly all LM-loss forgetting, still loses 5.9$\pm$0.8 points.
With the bare question the base model scores 58--62\%, AdamW loses 3.1$\pm$1.4 points and the projection 1.2$\pm$1.4; the increase in the correct option's negative log-probability falls from 0.27 to 0.15.
We read the template-specific drop as the fine-tuned model associating the template with a math answer rather than as lost knowledge, and use the template-free score as the downstream forgetting measure.
With 500 questions the standard error of accuracy is about 2 points, so these accuracy differences are indicative only.

Table~\ref{tab:downstream} and Figure~\ref{fig:downstream} extend the causal test to ARC-Challenge and MMLU.
The increase in the correct option's negative log-probability shows the same pattern on all three benchmarks: the principal-subspace projection reduces it by 55\% on MMLU, 33\% on ARC-Challenge and 43\% on bare ARC-Easy at 90\%, the $\|\Delta W\|_\Sigma$ penalty by similar amounts, and the random subspace of the same dimension by at most 8\%.
LoRA-Null and OPLoRA reduce it by at most 15\%, and LoRA-Null increases it on ARC-Challenge.
The reductions on ARC-Challenge and MMLU are smaller than the 90\% reduction in LM-loss forgetting, so part of the downstream degradation is not removed by protecting the principal input subspace.
The base model is close to chance on ARC-Challenge (30.0\%, four options) and MMLU (32.0\%), so accuracy changes there are within 1.7 points for every method except LoRA-Null on ARC-Challenge ($-2.8\pm0.4$) and are not informative.

\subsection{Which statistics are needed}
\label{sec:statistics}

\begin{table}[!htb]
\centering
\small
\caption{Principal-subspace projection (90\% energy) with statistics from different corpora and amounts of data (chunks of 256 tokens). 1B MetaMath, learning rate $2\times10^{-4}$, mean over three seeds. Columns: GSM8K accuracy (\%) and forgetting (increase in LM loss) on WikiText and C4; standard deviations of forgetting are at most 0.004.}
\label{tab:statistics}
\setlength{\tabcolsep}{4pt}
\begin{tabular}{llcccc}
\toprule
$\Sigma$ from & Chunks & $k$ & GSM8K & WikiText & C4 \\
\midrule
AdamW        & --  & --  & 18.5{\scriptsize$\pm$1.0} & 0.112 & 0.111 \\
WikiText     & 4   & 234 & 17.9{\scriptsize$\pm$0.9} & 0.029 & 0.042 \\
WikiText     & 16  & 427 & 18.0{\scriptsize$\pm$0.2} & 0.012 & 0.024 \\
WikiText     & 64  & 517 & 17.2{\scriptsize$\pm$2.2} & 0.008 & 0.015 \\
C4           & 16  & 548 & 16.6{\scriptsize$\pm$2.1} & 0.014 & \textbf{0.011} \\
\bottomrule
\end{tabular}
\end{table}

Table~\ref{tab:statistics} and Figure~\ref{fig:energy}c vary the corpus and amount of text from which $\Sigma$ is estimated.
Statistics from one corpus protect the other, consistent with a principal input subspace that is largely shared across general text, but each corpus is protected best by its own statistics (WikiText forgetting 0.012 with WikiText statistics against 0.014 with C4 statistics; C4 forgetting 0.011 with C4 statistics against 0.024 with WikiText statistics).
This comparison is not dimension-matched: at the same energy fraction the C4 subspace has more directions (548 against 427), which may account for part of its advantage.
Four chunks (about 1{,}000 tokens) already remove 74\% of WikiText forgetting, and more data helps further.
For $\|\Delta W\|_\Sigma$ as a predictor the choice of corpus matters little: its LOMO $R^2$ is similar whether $\Sigma$ comes from WikiText or C4, including when forgetting is measured on a different corpus from the statistics (0.67--0.79 at 3B).

\section{Discussion}
\label{sec:discussion}

\paragraph{Why the new-task KL does not transfer.}
The forward KL of \citet{shenfeld2026rlrazor} is measured on the new task, while forgetting is measured on other text.
The two are linked only through how the update acts on inputs that both distributions share.
Within one optimizer this link is stable, which is why KL tracks forgetting when learning rate or training length varies, and our results do not contradict that finding.
Across optimizers the link breaks: two updates can change the model's predictions on math problems by the same amount while acting very differently on the inputs a layer receives on general text.
The principal-subspace projection makes this explicit.
It leaves the new-task KL unchanged (1.88 vs.\ 1.93) and reduces forgetting ninefold, so a fixed KL budget does not bound forgetting.
Measuring KL on general text instead would avoid this, but then the predictor is the forgetting itself evaluated in a different way, and it needs the general-text distribution at every evaluation.

\paragraph{Why weight distance does not transfer.}
$\|\Delta W\|_F$ counts all input directions equally, whereas the inputs a layer receives on general text are strongly anisotropic: on the 1B model, 90\% of the input energy of the query and value projections lies in a subspace of 427 dimensions on average, about a fifth of the input dimension.
An update of a given Frobenius norm can therefore change general-text outputs a lot or hardly at all, depending on how it is aligned with this subspace.
MoFO illustrates the consequence.
It keeps $\|\Delta W\|_F$ small by updating few entries, but at matched $\|\Delta W\|_F$ it forgets almost twice as much as AdamW.
Staying close to the pretrained weights limits forgetting only to the extent that it limits the update on the principal input subspace.

\paragraph{Inputs and output sensitivity.}
The K-FAC form weights an update by two things: how much general-text input it receives ($\Sigma$) and how sensitive the general-text loss is to the output it changes ($G$).
The interventions show that the input side is causal in both adapter placements: removing the principal input subspace removes nearly all forgetting, and a random subspace of the same dimension removes none.
The output side matters across optimizers only when the MLP is adapted, where AdEMAMix forgets more than its input-weighted update size predicts and K-FAC accounts for the difference.
We have not intervened on the output side, for instance by projecting updates away from the leading eigenvectors of $G$, so its causal role is not established.

\paragraph{Practical use.}
Both quantities are estimated once on the base model from a small sample of general text: $\Sigma$ needs a forward pass and $G$ one backward pass, and for a rank-$r$ update either form reduces to the trace of a product of two $r\times r$ matrices, $A\Sigma A^\top$ and $B^\top GB$ (or $B^\top B$), which costs $O(rd^2)$ per layer and needs no data at evaluation time.
On our 1B model about a thousand tokens already identify a principal input subspace whose removal eliminates three quarters of the forgetting.
The K-FAC form can therefore be logged during training as a forgetting monitor that requires no held-out evaluation, and used to compare optimizers or adapter configurations by forgetting at matched task performance; with attention-only adapters the gradient-free $\|\Delta W\|_\Sigma$ serves equally well.
As a mitigation, the results suggest two rules.
First, the constraint has to hold during training: LoRA-Null, which starts in the null space of general-text activations but trains freely, ends with the same $\|\Delta W\|_\Sigma$ as AdamW and only 20\% less forgetting.
Second, a soft penalty is safer than a hard projection: penalizing $\|\Delta W\|_\Sigma$ removes most of the forgetting at no measurable cost in task accuracy, whereas a hard projection of 95\% of the input energy, or of 90\% when all linear layers are adapted, may cost two to four points.
Neither prevents the drop in accuracy on ARC-Easy posed with the training template, which we attribute to the model associating the template with the new task rather than to forgetting of general knowledge, and neither removes all of the increase in negative log-likelihood on ARC-Challenge and MMLU.

\paragraph{Limitations.}
We study two sizes from one model family, one task domain (grade-school math), supervised fine-tuning, and LoRA rather than full fine-tuning.
The 3B optimizer sweep and all experiments with LoRA on all linear layers use a single seed; the 1B attention-adapter sweeps and interventions use three.
Forgetting is measured mainly as language-modeling loss on general text, which is sensitive to small changes but does not directly measure capabilities; on downstream benchmarks the projection removes only part of the likelihood degradation on ARC-Challenge and MMLU, where the 1B model is close to chance.

\section{Conclusion}
\label{sec:conclusion}

We asked which property of a LoRA update determines forgetting, and tested candidate predictors by whether they carry over to optimizers they were not fitted on.
The new-task KL divergence and the weight distance, which fit forgetting within one optimizer, do not: optimizers whose updates differ in shape from AdamW's forget substantially more at equal KL and equal $\|\Delta W\|_F$.
The K-FAC form of the Fisher-weighted update size on general text does carry over, in every setting we tested; its gradient-free input factor carries over when the attention projections are adapted but not when the MLP is.
Removing the principal subspace of general-text inputs from the update removes most of the language-modeling-loss forgetting, while dimension-matched random and least-energy controls remove none.
Forgetting thus depends on where the update lands relative to general text more than on how far the model moves.
We suggest that claims about what predicts forgetting be tested across optimizers or other changes to the update's geometry, since agreement within a single optimizer does not distinguish a cause from a quantity that grows alongside it.

\bibliographystyle{plainnat}
\bibliography{refs}

\begin{thebibliography}{39}
\providecommand{\natexlab}[1]{#1}
\providecommand{\url}[1]{\texttt{#1}}
\expandafter\ifx\csname urlstyle\endcsname\relax
  \providecommand{\doi}[1]{doi: #1}\else
  \providecommand{\doi}{doi: \begingroup \urlstyle{rm}\Url}\fi

\bibitem[Biderman et~al.(2024)Biderman, Portes, Gonzalez~Ortiz, Paul,
  Greengard, Jennings, King, Havens, Chiley, Frankle, Blakeney, and
  Cunningham]{biderman2024lora}
Dan Biderman, Jacob Portes, Jose~Javier Gonzalez~Ortiz, Mansheej Paul, Philip
  Greengard, Connor Jennings, Daniel King, Sam Havens, Vitaliy Chiley, Jonathan
  Frankle, Cody Blakeney, and John~P. Cunningham.
\newblock {LoRA} learns less and forgets less.
\newblock \emph{Transactions on Machine Learning Research}, 2024.
\newblock arXiv:2405.09673.

\bibitem[Chen et~al.(2025)Chen, Wang, Zhang, Lin, Zhang, Sun, Ding, and
  Sun]{chen2025mofo}
Yupeng Chen, Senmiao Wang, Yushun Zhang, Zhihang Lin, Haozhe Zhang, Weijian
  Sun, Tian Ding, and Ruoyu Sun.
\newblock {MoFO}: Momentum-filtered optimizer for mitigating forgetting in
  {LLM} fine-tuning.
\newblock \emph{Transactions on Machine Learning Research}, 2025.
\newblock arXiv:2407.20999.

\bibitem[Clark et~al.(2018)Clark, Cowhey, Etzioni, Khot, Sabharwal, Schoenick,
  and Tafjord]{clark2018arc}
Peter Clark, Isaac Cowhey, Oren Etzioni, Tushar Khot, Ashish Sabharwal, Carissa
  Schoenick, and Oyvind Tafjord.
\newblock Think you have solved question answering? {Try} {ARC}, the {AI2}
  reasoning challenge.
\newblock \emph{arXiv preprint arXiv:1803.05457}, 2018.

\bibitem[Cobbe et~al.(2021)Cobbe, Kosaraju, Bavarian, Chen, Jun, Kaiser,
  Plappert, Tworek, Hilton, Nakano, Hesse, and Schulman]{cobbe2021gsm8k}
Karl Cobbe, Vineet Kosaraju, Mohammad Bavarian, Mark Chen, Heewoo Jun, Lukasz
  Kaiser, Matthias Plappert, Jerry Tworek, Jacob Hilton, Reiichiro Nakano,
  Christopher Hesse, and John Schulman.
\newblock Training verifiers to solve math word problems.
\newblock \emph{arXiv preprint arXiv:2110.14168}, 2021.

\bibitem[Doan et~al.(2021)Doan, Bennani, Mazoure, Rabusseau, and
  Alquier]{doan2021ntk}
Thang Doan, Mehdi Bennani, Bogdan Mazoure, Guillaume Rabusseau, and Pierre
  Alquier.
\newblock A theoretical analysis of catastrophic forgetting through the {NTK}
  overlap matrix.
\newblock In \emph{International Conference on Artificial Intelligence and
  Statistics (AISTATS)}, 2021.

\bibitem[Evron et~al.(2022)Evron, Moroshko, Ward, Srebro, and
  Soudry]{evron2022catastrophic}
Itay Evron, Edward Moroshko, Rachel Ward, Nati Srebro, and Daniel Soudry.
\newblock How catastrophic can catastrophic forgetting be in linear regression?
\newblock In \emph{Conference on Learning Theory (COLT)}, 2022.

\bibitem[Fang et~al.(2025)Fang, Jiang, Wang, Ma, Jie, Wang, He, and
  Chua]{fang2025alphaedit}
Junfeng Fang, Houcheng Jiang, Kun Wang, Yunshan Ma, Shi Jie, Xiang Wang,
  Xiangnan He, and Tat-seng Chua.
\newblock {AlphaEdit}: Null-space constrained knowledge editing for language
  models.
\newblock In \emph{International Conference on Learning Representations
  (ICLR)}, 2025.

\bibitem[Fang et~al.(2026)Fang, Tzou, Valkov, and Chappidi]{fang2026nblora}
Wenzhi Fang, Nicholas Tzou, Lazar Valkov, and Srinivas Chappidi.
\newblock Reasoning-preserving fine-tuning of post-{RL} {LLMs} with null-basis
  {LoRA}.
\newblock \emph{arXiv preprint arXiv:2609.25618}, 2026.

\bibitem[Grattafiori et~al.(2024)]{grattafiori2024llama3}
Aaron Grattafiori et~al.
\newblock The {Llama} 3 herd of models.
\newblock \emph{arXiv preprint arXiv:2407.21783}, 2024.

\bibitem[Harmon et~al.(2026)Harmon, Hochlehnert, Bethge, and
  Prabhu]{harmon2025mapping}
Jackson Harmon, Andreas Hochlehnert, Matthias Bethge, and Ameya Prabhu.
\newblock Mapping post-training forgetting in language models at scale.
\newblock In \emph{International Conference on Learning Representations
  (ICLR)}, 2026.
\newblock arXiv:2510.17776.

\bibitem[Hendrycks et~al.(2021)Hendrycks, Burns, Basart, Zou, Mazeika, Song,
  and Steinhardt]{hendrycks2021mmlu}
Dan Hendrycks, Collin Burns, Steven Basart, Andy Zou, Mantas Mazeika, Dawn
  Song, and Jacob Steinhardt.
\newblock Measuring massive multitask language understanding.
\newblock In \emph{International Conference on Learning Representations
  (ICLR)}, 2021.

\bibitem[Hsu et~al.(2024)Hsu, Tsai, Lin, Chen, Yu, and Huang]{hsu2024safelora}
Chia-Yi Hsu, Yu-Lin Tsai, Chih-Hsun Lin, Pin-Yu Chen, Chia-Mu Yu, and Chun-Ying
  Huang.
\newblock Safe {LoRA}: The silver lining of reducing safety risks when
  finetuning large language models.
\newblock In \emph{Advances in Neural Information Processing Systems
  (NeurIPS)}, 2024.

\bibitem[Hu et~al.(2022)Hu, Shen, Wallis, Allen-Zhu, Li, Wang, Wang, and
  Chen]{hu2022lora}
Edward~J. Hu, Yelong Shen, Phillip Wallis, Zeyuan Allen-Zhu, Yuanzhi Li, Shean
  Wang, Lu~Wang, and Weizhu Chen.
\newblock {LoRA}: Low-rank adaptation of large language models.
\newblock In \emph{International Conference on Learning Representations}, 2022.

\bibitem[Jiang et~al.(2025)Jiang, Jiang, Li, Xue, Zhou, Song, Lian, and
  Wei]{jiang2025function}
Gangwei Jiang, Caigao Jiang, Zhaoyi Li, Siqiao Xue, Jun Zhou, Linqi Song, Defu
  Lian, and Ying Wei.
\newblock Unlocking the power of function vectors for characterizing and
  mitigating catastrophic forgetting in continual instruction tuning.
\newblock In \emph{International Conference on Learning Representations
  (ICLR)}, 2025.
\newblock arXiv:2502.11019.

\bibitem[Jiang et~al.(2026)Jiang, Jiang, Jiang, Gao, Bi, Ren, Li, Du, Liu, and
  Li]{jiang2026kore}
Kailin Jiang, Hongbo Jiang, Ning Jiang, Zhi Gao, Jinhe Bi, Yuchen Ren, Bin Li,
  Yuntao Du, Lei Liu, and Qing Li.
\newblock {KORE}: Enhancing knowledge injection for large multimodal models via
  knowledge-oriented controls.
\newblock In \emph{International Conference on Machine Learning (ICML)}, 2026.
\newblock arXiv:2510.19316.

\bibitem[Kalajdzievski(2024)]{kalajdzievski2024scaling}
Damjan Kalajdzievski.
\newblock Scaling laws for forgetting when fine-tuning large language models.
\newblock \emph{arXiv preprint arXiv:2401.05605}, 2024.

\bibitem[Kirkpatrick et~al.(2017)Kirkpatrick, Pascanu, Rabinowitz, Veness,
  Desjardins, Rusu, Milan, Quan, Ramalho, Grabska-Barwinska, Hassabis, Clopath,
  Kumaran, and Hadsell]{kirkpatrick2017ewc}
James Kirkpatrick, Razvan Pascanu, Neil Rabinowitz, Joel Veness, Guillaume
  Desjardins, Andrei~A. Rusu, Kieran Milan, John Quan, Tiago Ramalho, Agnieszka
  Grabska-Barwinska, Demis Hassabis, Claudia Clopath, Dharshan Kumaran, and
  Raia Hadsell.
\newblock Overcoming catastrophic forgetting in neural networks.
\newblock \emph{Proceedings of the National Academy of Sciences}, 2017.
\newblock arXiv:1612.00796.

\bibitem[Liang et~al.(2026)Liang, Chen, Liu, and Liu]{liang2024cautious}
Kaizhao Liang, Lizhang Chen, Bo~Liu, and Qiang Liu.
\newblock Cautious optimizers: Improving training with one line of code.
\newblock In \emph{International Conference on Learning Representations
  (ICLR)}, 2026.
\newblock arXiv:2411.16085.

\bibitem[Liang and Li(2024)]{liang2024inflora}
Yan-Shuo Liang and Wu-Jun Li.
\newblock {InfLoRA}: Interference-free low-rank adaptation for continual
  learning.
\newblock In \emph{Proceedings of the IEEE/CVF Conference on Computer Vision
  and Pattern Recognition (CVPR)}, 2024.

\bibitem[Loshchilov and Hutter(2019)]{loshchilov2019adamw}
Ilya Loshchilov and Frank Hutter.
\newblock Decoupled weight decay regularization.
\newblock In \emph{International Conference on Learning Representations}, 2019.

\bibitem[Lu et~al.(2025)Lu, Qian, Yuan, Jiang, and Wang]{lu2025clora}
Yuheng Lu, Bingshuo Qian, Caixia Yuan, Huixing Jiang, and Xiaojie Wang.
\newblock Controlled low-rank adaptation with subspace regularization for
  continued training on large language models.
\newblock In \emph{Proceedings of ACL}, 2025.

\bibitem[Marek et~al.(2026)Marek, Cho, Qiu, Chunara, Izmailov, and
  Wilson]{marek2026forgetting}
Martin Marek, Dongkyu Cho, Shikai Qiu, Rumi Chunara, Pavel Izmailov, and
  Andrew~Gordon Wilson.
\newblock Forgetting in language models: Capacity, optimization, and
  self-generated replay.
\newblock \emph{arXiv preprint arXiv:2605.26097}, 2026.

\bibitem[Merity et~al.(2017)Merity, Xiong, Bradbury, and
  Socher]{merity2017pointer}
Stephen Merity, Caiming Xiong, James Bradbury, and Richard Socher.
\newblock Pointer sentinel mixture models.
\newblock In \emph{International Conference on Learning Representations}, 2017.

\bibitem[Pagliardini et~al.(2025)Pagliardini, Ablin, and
  Grangier]{pagliardini2024ademamix}
Matteo Pagliardini, Pierre Ablin, and David Grangier.
\newblock The {AdEMAMix} optimizer: Better, faster, older.
\newblock In \emph{International Conference on Learning Representations
  (ICLR)}, 2025.
\newblock arXiv:2409.03137.

\bibitem[Quercia et~al.(2026)Quercia, Bangun, Assent, and
  Scharr]{quercia2026least}
Alessio Quercia, Arya Bangun, Ira Assent, and Hanno Scharr.
\newblock Least but not last: Fine-tuning intermediate principal components for
  better performance-forgetting trade-offs.
\newblock \emph{arXiv preprint arXiv:2602.03493}, 2026.

\bibitem[Raffel et~al.(2020)Raffel, Shazeer, Roberts, Lee, Narang, Matena,
  Zhou, Li, and Liu]{raffel2020t5}
Colin Raffel, Noam Shazeer, Adam Roberts, Katherine Lee, Sharan Narang, Michael
  Matena, Yanqi Zhou, Wei Li, and Peter~J. Liu.
\newblock Exploring the limits of transfer learning with a unified text-to-text
  transformer.
\newblock \emph{Journal of Machine Learning Research}, 21\penalty0
  (140):\penalty0 1--67, 2020.

\bibitem[Ritter et~al.(2018)Ritter, Botev, and Barber]{ritter2018online}
Hippolyt Ritter, Aleksandar Botev, and David Barber.
\newblock Online structured {L}aplace approximations for overcoming
  catastrophic forgetting.
\newblock In \emph{Advances in Neural Information Processing Systems
  (NeurIPS)}, 2018.
\newblock arXiv:1805.07810.

\bibitem[Rofin et~al.(2026)Rofin, Varre, and Flammarion]{rofin2026learning}
Mark Rofin, Aditya Varre, and Nicolas Flammarion.
\newblock (how) learning rates regulate catastrophic overtraining.
\newblock In \emph{Conference on Language Modeling (COLM)}, 2026.
\newblock arXiv:2604.13627.

\bibitem[Saha et~al.(2021)Saha, Garg, and Roy]{saha2021gpm}
Gobinda Saha, Isha Garg, and Kaushik Roy.
\newblock Gradient projection memory for continual learning.
\newblock In \emph{International Conference on Learning Representations
  (ICLR)}, 2021.

\bibitem[Shenfeld et~al.(2026)Shenfeld, Pari, and Agrawal]{shenfeld2026rlrazor}
Idan Shenfeld, Jyothish Pari, and Pulkit Agrawal.
\newblock {RL}'s razor: Why online reinforcement learning forgets less.
\newblock In \emph{International Conference on Learning Representations
  (ICLR)}, 2026.
\newblock arXiv:2509.04259.

\bibitem[Shuttleworth et~al.(2025)Shuttleworth, Andreas, Torralba, and
  Sharma]{shuttleworth2025illusion}
Reece Shuttleworth, Jacob Andreas, Antonio Torralba, and Pratyusha Sharma.
\newblock {LoRA} vs full fine-tuning: An illusion of equivalence.
\newblock In \emph{Advances in Neural Information Processing Systems
  (NeurIPS)}, 2025.
\newblock arXiv:2410.21228.

\bibitem[Tang et~al.(2026)Tang, Hu, Liu, Ding, Zhang, Wu, and
  Zhang]{tang2025loranull}
Pengwei Tang, Xiaolin Hu, Yong Liu, Lizhong Ding, Dongjie Zhang, Xing Wu, and
  Debing Zhang.
\newblock Put the space of {LoRA} initialization to the extreme to preserve
  pre-trained knowledge.
\newblock In \emph{Proceedings of the AAAI Conference on Artificial
  Intelligence}, 2026.
\newblock arXiv:2503.02659.

\bibitem[Wang et~al.(2025)Wang, Li, Wang, Chen, and Chen]{wang2025milora}
Hanqing Wang, Yixia Li, Shuo Wang, Guanhua Chen, and Yun Chen.
\newblock {MiLoRA}: Harnessing minor singular components for
  parameter-efficient {LLM} finetuning.
\newblock In \emph{Proceedings of NAACL}, 2025.

\bibitem[Wang et~al.(2021)Wang, Li, Sun, and Xu]{wang2021nscl}
Shipeng Wang, Xiaorong Li, Jian Sun, and Zongben Xu.
\newblock Training networks in null space of feature covariance for continual
  learning.
\newblock In \emph{Proceedings of the IEEE/CVF Conference on Computer Vision
  and Pattern Recognition (CVPR)}, 2021.

\bibitem[Wang et~al.(2023)Wang, Chen, Ge, Xia, Bao, Zheng, Zhang, Gui, and
  Huang]{wang2023olora}
Xiao Wang, Tianze Chen, Qiming Ge, Han Xia, Rong Bao, Rui Zheng, Qi~Zhang, Tao
  Gui, and Xuanjing Huang.
\newblock Orthogonal subspace learning for language model continual learning.
\newblock In \emph{Findings of EMNLP}, 2023.

\bibitem[Xiong and Xie(2026)]{xiong2026oplora}
Yifeng Xiong and Xiaohui Xie.
\newblock {OPLoRA}: Orthogonal projection {LoRA} prevents catastrophic
  forgetting during parameter-efficient fine-tuning.
\newblock In \emph{Proceedings of the AAAI Conference on Artificial
  Intelligence}, 2026.
\newblock arXiv:2510.13003.

\bibitem[Yang et~al.(2024)Yang, Li, Zhou, Song, Wu, Nie, and
  Ghanem]{yang2024corda}
Yibo Yang, Xiaojie Li, Zhongzhu Zhou, Shuaiwen~Leon Song, Jianlong Wu, Liqiang
  Nie, and Bernard Ghanem.
\newblock {CorDA}: Context-oriented decomposition adaptation of large language
  models for task-aware parameter-efficient fine-tuning.
\newblock In \emph{Advances in Neural Information Processing Systems
  (NeurIPS)}, 2024.

\bibitem[Yoo et~al.(2026)Yoo, Kim, Joo, Bang, and Kim]{yoo2026spacelora}
Seunghyun Yoo, Kiseok Kim, Hyeontae Joo, Junyeop Bang, and Hwangnam Kim.
\newblock {SPACE-LoRA}: Allocating activation-subspace protection for continual
  learning.
\newblock \emph{arXiv preprint arXiv:2609.34453}, 2026.

\bibitem[Yu et~al.(2024)Yu, Jiang, Shi, Yu, Liu, Zhang, Kwok, Li, Weller, and
  Liu]{yu2024metamath}
Longhui Yu, Weisen Jiang, Han Shi, Jincheng Yu, Zhengying Liu, Yu~Zhang,
  James~T. Kwok, Zhenguo Li, Adrian Weller, and Weiyang Liu.
\newblock {MetaMath}: Bootstrap your own mathematical questions for large
  language models.
\newblock In \emph{International Conference on Learning Representations}, 2024.

\end{thebibliography}
\end{document}